%% file: main.tex
\pdfoutput=1
\documentclass[conference]{IEEEtran}
\usepackage{times}
\usepackage[numbers]{natbib}
\usepackage{booktabs}
\usepackage{graphicx}
\usepackage{amsmath,amssymb}
\usepackage{afterpage}
\usepackage[bookmarks=true]{hyperref}

\newcommand{\sysname}{\mbox{WiLingo-Nav}}

\begin{document}

\title{Pinpointing Targets Beyond Line of Sight:\\Zero-Shot Wi-Fi Grounding for VLM Navigation}

\author{\IEEEauthorblockN{Lihao Wang\textsuperscript{1}, Jienan Chen\textsuperscript{1}, Yunze Xiao\textsuperscript{2}, Zihan Wang\textsuperscript{3}, Tianmin Shu\textsuperscript{1}, Renjie Zhao\textsuperscript{1}}
\IEEEauthorblockA{\textsuperscript{1}Johns Hopkins University \qquad \textsuperscript{2}Carnegie Mellon University \qquad \textsuperscript{3}Abaka AI}}

\maketitle

\input{latex/abstract}

\IEEEpeerreviewmaketitle

\input{latex/intro}
\input{latex/related}
\input{latex/problem}
\input{latex/method}
\input{latex/experiments}
\input{latex/conclusion}

\bibliographystyle{plainnat}
\bibliography{references}

\end{document}

%% file: latex/abstract.tex
\begin{abstract}
Robots that search for an object with a camera can explore where it is likely to be, but they find the target only once it comes into view and cannot tell it from other objects of its kind.
Many target devices already emit wireless signals (such as Wi-Fi and BLE), which pass through walls and could tell the robot where to search and which object is the target.
However, existing wireless navigation methods rely on policies trained in simulation, which face a sim-to-real gap, are tied to one kind of robot and its sensors, and stop near the signal's source without identifying the target.
Zero-shot navigation with pre-trained vision-language models (VLMs) needs no such training and recognizes the objects in view, but a VLM is not trained to understand wireless signals.
We propose \sysname, which lets a VLM use them zero-shot by \emph{grounding} Wi-Fi for the model in space, in language and in action.
The robot's belief about the device's position, which can lie beyond the space it has explored, is registered in one frame with what its camera has observed.
The model is told in words how far this belief can be trusted, and it acts through tools that a planner executes, including active Wi-Fi tools that measure or verify a position.
On 1009 tasks in simulated homes, adding Wi-Fi raises the rate at which the same VLM reaches and identifies the target from 16.4\% to 55.7\%, and it reaches the target in 64.2\% of the tasks, against 50.2\% for a trained Wi-Fi policy.
\sysname{} also succeeds in four trials on a real TurtleBot~4.
\end{abstract}

%% file: latex/intro.tex
\section{Introduction}
\afterpage{%
\begin{figure}[t]
\centering
\includegraphics[width=0.90\linewidth]{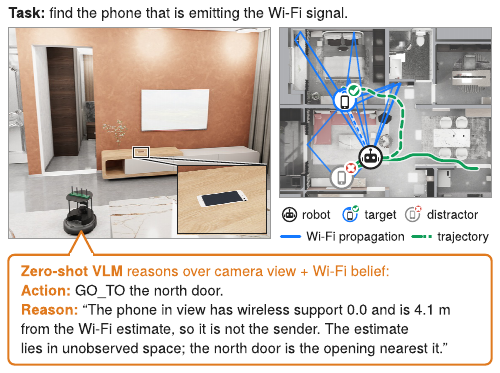}
\vspace{-4mm}
\caption{Navigation to a Wi-Fi-emitting device beyond the line of sight: the target phone is in another room. \emph{Left:} the phone in view (enlarged) is not the one. \emph{Right:} top view with the signal's propagation paths and the trajectory (solid: walked, dashed: planned). The direct path (blue, dashed) is blocked, and the signal reaches the robot only along indirect paths. \emph{Bottom:} an example decision of the zero-shot VLM. Fig.~\ref{fig:method} shows the VLM's input.
}
\vspace{-6mm}
\label{fig:overview}
\end{figure}
}
A robot asked to fetch a phone left somewhere at home can search the places where phones are usually left, but it learns nothing about this one until it comes into view, and may not tell it from a similar model.
Recent zero-shot navigation methods, built on pre-trained vision-language models (VLMs), search in this way with no task-specific training: the model knows where things are usually found and directs the exploration~\cite{esc,vlfm,openfrontier}.
They rely on the camera alone, however, so the target is found only once it comes into view and cannot be told from other objects of its kind.

Many of the things a robot is asked for -- a television, a laptop, a phone -- already emit Wi-Fi, and every packet carries the address of its sender, so a robot can tell which device it is hearing.
With a few antennas, the robot can also measure the direction from which a packet arrives, from the phase differences between the antennas.
Because Wi-Fi passes through walls, the measurements taken as the robot moves indicate where the device is before anything is in view, without additional infrastructure in the building.
We study navigation to such a target beyond line of sight: the target belongs to a given category and is specified by the Wi-Fi it emits, and the robot must reach it and identify it, pointing out the object the signal comes from.

Existing wireless navigation methods train a policy in simulation and reach the source of a signal in unseen buildings~\cite{vifinav,rfcues,li2023digitaltwin}.
Such a policy, however, is learned from the observations of one kind of robot, so a different body or sensor requires retraining. Moreover, in visual navigation, policies trained in simulation have lost most of their success outside the simulator~\cite{gervet2023navigating}.
Finally, the wireless policies only stop near the source of the signal, which is a different problem from identifying the target. The signal leads to a place rather than to an object: if a phone, a laptop and a router are on the same desk, a robot that stops at the desk still does not know which of the three is the target.

Combining the two lines of work would bring the benefits of both: with no training, Wi-Fi would lead the robot towards the target before anything is in view, and a VLM, which recognizes the objects in view, could then tell the target from the objects around it by its category, and from others of its kind by the signal.
However, the combination raises three challenges.
\textbf{(i) A VLM is not trained to understand Wi-Fi measurements.}
A Wi-Fi measurement is a set of complex numbers, one per antenna and frequency. A VLM can read these numbers as text, but it has not learned what they say about where the device is, so the signal has to be brought into a form the model already understands.
\textbf{(ii) Wi-Fi measurements cannot be fully trusted.}
Indoor wireless signals reach the robot not only directly but also after bouncing off walls and furniture, so the direction a measurement indicates may be that of a reflection rather than of the device.
The VLM must therefore know how far to trust the Wi-Fi evidence and how to weigh it against what the camera shows.
\textbf{(iii) Existing navigation tools cannot improve the Wi-Fi evidence.}
Recent zero-shot navigation systems let a VLM act by calling tools, such as going to a place or looking around~\cite{agenticnav,harnessvln}, but these tools were designed for the camera and do not help when the Wi-Fi evidence is doubtful, as in (ii).
Thus, the robot needs tools to measure from a place that settles the doubt and to verify that the signal is strongest at a likely position.

To address these challenges, we propose \sysname, a zero-shot VLM navigation system that uses Wi-Fi. The key idea is to \emph{ground} Wi-Fi for the VLM in space, in language and in action, instead of aligning Wi-Fi with the VLM in feature space by training.
For the first challenge, \textbf{spatial grounding} fuses the Wi-Fi measurements into a \emph{belief}, a probability distribution over the device's possible positions, which may lie beyond the space the robot has explored.
This belief is registered in the same frame as the objects the camera has found, so the VLM sees how much of the belief falls on each object.
For the second challenge, \textbf{language grounding} explains the Wi-Fi evidence to the VLM in words: what each quantity establishes, what it does not, and how to weigh it against the camera.
For the third challenge, \textbf{action grounding} lets the VLM call tools that a planner executes, including two active Wi-Fi tools, one to measure where two candidate positions can be told apart and one to verify a likely position.

On 1009 tasks in 42 simulated homes, \sysname{} reaches and identifies the target in 55.7\% of the tasks, against 16.4\% for the same VLM without Wi-Fi, and it reaches the target in 64.2\%, against 50.2\% for a trained Wi-Fi policy.
\sysname{} also succeeds in four trials on a real TurtleBot~4.

In summary, our contributions are:
\begin{itemize}
\item \sysname, to our knowledge the first system to bring Wi-Fi into zero-shot VLM navigation, with the signal grounded for the model in space, language and action.
\item \emph{A Wi-Fi representation a VLM can reason over}: a belief over the device's possible positions in the same frame as the objects the camera found, the share of this belief on each object, and words that explain this evidence.
\item \emph{A tool harness between the VLM and the robot}: navigation tools that a planner executes, and two active Wi-Fi tools, one to measure where two candidate positions can be told apart and one to verify a likely position.
\item An evaluation in simulation against a trained Wi-Fi policy and VLM navigation without Wi-Fi, with ablations, and trials on a real robot.
\end{itemize}

%% file: latex/related.tex
\begin{figure*}[t]
\centering
\includegraphics[width=0.80\textwidth]{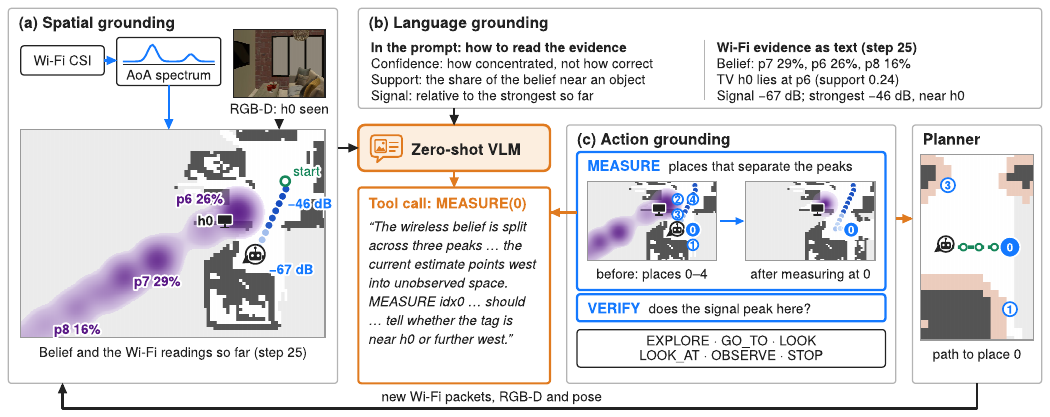}
\caption{Overview of \sysname{} on one decision (target: a television). \emph{(a)} Wi-Fi readings are fused into a probability distribution over the device's possible positions (purple, here with three peaks) on the map, where the camera has found one television (h0); blue dots mark past readings. \emph{(b)} The prompt teaches how to read this evidence, which is also given as text. \emph{(c)} The VLM calls \textsc{measure}, which offers places (0--4) where a new reading would separate the peaks, and picks place~0, where the readings leave one peak, at h0. Green: start and planned path; orange: the model's decision.}
\label{fig:method}
\vspace{-5mm}
\end{figure*}

\section{Related Work}

\textbf{Wireless navigation and radio-based object search.}
RFID-based object search reads passive tags only within a few metres of the reader~\cite{rfid_deyle2008,rfusion}, which is too short to guide a search across the rooms of a home.
Wireless navigation methods train a model in simulation to navigate to the source or to localize it, mostly by reinforcement learning~\cite{yin2024icra,li2023digitaltwin,vifinav,rfcues,maplerf}.
The navigation policies stop once the robot is close to the source, without identifying the target, and each model depends on the robot and sensors it was trained with.
In contrast, \sysname{} identifies the target without training.

\textbf{VLM-based navigation.}
Zero-shot object search with pre-trained language and vision-language models~\cite{esc,vlfm,openfrontier}, agentic systems that give a VLM navigation tools~\cite{agenticnav,harnessvln}, and instance search from an image or a description~\cite{goat} all take the camera as their only source of information about the goal.
These methods therefore cannot observe a target in a room the robot has not entered, or separate two objects that look alike.
\sysname{} adds Wi-Fi to handle both cases.

\textbf{Non-visual signals for language models.}
In audio-visual navigation, sound reaches the language model through a learned component~\cite{rila,raonav}, so a new signal such as Wi-Fi would need its own training.
Other work needs no training because it writes sensor readings into the prompt as plots or text, to search for an odour source~\cite{llm_odor} or to recognize what a recording shows~\cite{bymyeyes,wichat}.
In these systems the language model reads each reading or recording as it comes, and has no means to ask for a measurement that would settle an ambiguity.
\sysname{} instead gives the VLM a belief over the device's position that is updated with every step, and tools to measure or to verify a position when this evidence is doubtful.

%% file: latex/problem.tex
\section{Problem Statement}
\label{sec:problem}

\textbf{Task.} In an unknown environment, one object, the \emph{target}, carries a stationary Wi-Fi device, either built in or as a small tag (like AirTag).
The robot is given the category of the target and the MAC address of the device, which each of its packets carries, so the robot can pick out its signal.
\textbf{Observations and actions.} At each step $t$, the robot observes an RGB-D image, its pose, with position $\mathbf{p}_t$, and the Wi-Fi packets it overhears from the device. The robot only listens to these packets, without connecting to the device or using any infrastructure.
At each step the robot moves forward, turns left or right, or issues \textsc{stop}, within a limited number of steps (values in Section~\ref{sec:setup}).
\textsc{stop} ends the episode, and with it the robot \emph{identifies} the target by pointing out, among the objects it has detected, the one the signal comes from, or none.
\textbf{Success.} The episode succeeds if the robot stops within 0.1\,m of a viewpoint of the target and identifies it. As in object-goal navigation~\cite{batra2020objectnav}, a viewpoint is a position within 1\,m of the target from which the target is in view. The identification is correct if the object identified by the robot is within 0.5\,m of the target's bounding box and nearer to this bounding box than to that of any other object of the same category.
The robot \emph{reaches} the target when it meets the distance criterion, regardless of the identification.

%% file: latex/method.tex
\section{Method}

\label{sec:overview}
As illustrated in Fig.~\ref{fig:method}, \sysname{} adopts a hierarchical design in which a VLM, used zero-shot, serves as the high-level decision maker and a navigation planner executes its decisions.
The VLM is queried only at decision points, where it receives the camera view together with the Wi-Fi evidence placed on the map the robot builds as it explores, and responds with a single tool call and the reason for choosing it.

\subsection{Spatial grounding}
\label{sec:spatial}
A VLM can read raw Wi-Fi measurements as numbers, but it has not learned what they say about where the device is (challenge~(i)).
We therefore ground Wi-Fi in space, i.e., we turn the measurements into the positions where the device is likely to be. These positions are drawn on a top-view map, which is an image that a VLM can already read, together with the objects that the camera has found (Fig.~\ref{fig:method}a), so the VLM sees the Wi-Fi evidence in the same space as the objects.

\textbf{A single Wi-Fi measurement is ambiguous.}
The signal of a packet travels a slightly different distance to each antenna of the receiver, and the resulting phase differences, recorded in the channel state information (CSI), depend on the direction the signal comes from.
For each overheard packet we compute an angle-of-arrival spectrum $S_t$ with SpotFi~\cite{spotfi}, which scores every direction by how well a signal from this direction agrees with the measured CSI.
We use a linear array of four antennas, as found on commodity Wi-Fi routers~\cite{wiros}, because a linear array has the widest aperture and therefore the finest angular resolution for a given number of antennas. A robot that only listens cannot improve this resolution by moving, because synthesizing a larger aperture from motion~\cite{jadhav2022wireless} requires the device to cooperate~\cite{wiros}.
However, a linear array cannot tell a direction from its mirror image on the other side of the array, and indoors the signal also arrives after bouncing off walls and furniture (Fig.~\ref{fig:overview}, right). Consequently, the spectrum has several peaks, and the strongest peak can be a reflection when a wall blocks the direct path.
Unlike a camera image, which shows an object where the object is, one measurement thus gives several candidate directions without telling which of them leads to the device.

\textbf{Accumulating measurements into a belief.}
The robot takes a new measurement at every step, and since reflections and mirror images change as the robot moves, only the true position of the device agrees with most of the measurements.
We therefore keep a \emph{belief} $b_t(\mathbf{x})$, the probability that the device lies in cell $\mathbf{x}$ after $t$ measurements, and update it with every new measurement instead of committing to a single position. The VLM can then see when several places are still possible (challenge~(ii)) and decide whether to act on the Wi-Fi evidence or to measure again.
The belief is stored on a grid of 0.5\,m cells and is initialized uniformly.
For a measurement taken at position $\mathbf{p}_t$ with array heading $\psi_t$, a signal from cell $\mathbf{x}$ would arrive at the angle $\theta_t(\mathbf{x}) = \psi_t - \angle(\mathbf{x}-\mathbf{p}_t)$. The spectrum of a linear array is a function of $\sin\theta$, which takes the same value for a direction and its mirror image. We read the measured spectrum $S_t$ at $\sin\theta_t(\mathbf{x})$, add a small floor $\epsilon$, and use the result as the likelihood in Bayes' rule:
\begin{equation}
b_t(\mathbf{x}) \;\propto\; b_{t-1}(\mathbf{x})\,\bigl(S_t(\sin\theta_t(\mathbf{x})) + \epsilon\bigr) .
\label{eq:fusion}
\end{equation}
We min--max normalize $S_t$ to $[0, 1]$, so that an unusually strong packet does not outweigh the others. Because the spectrum is not a calibrated likelihood, the floor $\epsilon$ keeps a single misleading spectrum from ruling out a cell.

\textbf{What the VLM is shown.}
As in zero-shot navigation~\cite{esc,vlfm}, the robot builds an occupancy map from depth, and an open-vocabulary object detector places each detection of the requested category on this map, where detections of the same object are merged into one numbered object (h0, h1, \dots).
The belief is drawn on the same map, on a logarithmic scale, which keeps the most likely position from hiding less likely ones.
To help the VLM read the map, we also give the main properties of the belief as numbers.
The \emph{estimate} is the probability-weighted mean position, and its \emph{confidence} is the probability near the most likely cell. We list the main \emph{peaks}, i.e., the local maxima of $b_t$ that lie apart from each other, each with the probability around it. We add the position where the strongest directions of the readings intersect when it lies far from every peak. This position does not come from the belief, so it gives the VLM another candidate when the belief is concentrated in a wrong place.
Each object $o$ found at $\mathbf{y}_o$ receives a \emph{support}, the share of the belief near the object, weighted by distance: $u_t(o) = \sum_{\mathbf{x}} b_t(\mathbf{x}) \exp(-\|\mathbf{x}-\mathbf{y}_o\|^2 / 2\rho^2)$ with $\rho = 1$\,m.
Finally, the text gives the signal strength of the latest packets and the strongest reading so far with its place.

\subsection{Language grounding}
\label{sec:language}
With spatial grounding the VLM sees the Wi-Fi evidence, but a VLM has not learned how a Wi-Fi measurement can be wrong or how far to trust it against the camera (challenge~(ii)).
We therefore design language grounding, which explains the Wi-Fi evidence to the VLM in words. A system prompt explains how to read the evidence, and a message at each decision gives the current evidence.

\textbf{Explaining the Wi-Fi evidence to the VLM.}
We design a system prompt that describes the task, the robot and the tools, and then explains the quantities of Section~\ref{sec:spatial}. This prompt is the same at every decision.
For each quantity, the prompt defines what the quantity establishes and what it does not.
For example, a confidence close to one does not necessarily mean that the belief is concentrated in the right place, because the measurements so far can also agree with a wrong position.
Definitions alone do not tell the VLM what to do when the Wi-Fi evidence and the camera disagree. We therefore also include six short examples of such cases, each naming the explanations and the corresponding actions. For instance, the robot stands at an object of the requested category while a confident estimate lies several metres away: either the object is not the target or the estimate is wrong, and the example suggests looking near the estimate or measuring from another position.
The examples are manually designed without training.

\textbf{Showing the evidence at each decision.}
Each decision is a separate request, and the VLM keeps no memory of earlier ones. We therefore send the VLM a message with everything that the decision depends on, including:
(1) the map of Section~\ref{sec:spatial} as an image (Fig.~\ref{fig:method}a), because a top-view map helps a VLM relate the belief to the explored space~\cite{topvnav};
(2) the quantities of Section~\ref{sec:spatial} as text (Fig.~\ref{fig:method}b), because exact values cannot be read off an image;
(3) the current camera view and a record of the recent decisions, as in recent zero-shot navigation~\cite{agenticnav,harnessvln}; and
(4) the arguments each tool accepts and the outcome of the last action.

\subsection{Action grounding}
\label{sec:action}
VLMs are poor at issuing low-level motion commands~\cite{raonav}, so we design a \emph{harness}, a layer between the VLM and the robot.
The harness offers the VLM a set of tools, executes the chosen tool with a path planner on the occupancy map, e.g., fast marching~\cite{sethian1996fmm}, and reports how the call ended.
General navigation tools, however, only move the robot and take photos, so the robot localizes the device only passively, from the readings along the way (challenge~(iii)).
Therefore, we also design two active Wi-Fi tools, \textsc{measure} and \textsc{verify}.
The VLM is asked again when the tool ends, when the Wi-Fi evidence changes (the estimate becomes confident or moves), and at regular intervals while exploring.

\textbf{Tools to explore, approach and look.}
We design six general navigation tools.
To explore, \textsc{explore} lets the planner walk towards the nearest \emph{frontier}, the boundary between explored and unexplored space, or, once a Wi-Fi estimate exists, towards the reachable place nearest the estimate.
To approach a place, \textsc{go\_to} walks to a position on the map, for example a found object, a frontier or the estimate.
To look, \textsc{look} makes a full turn on the spot and runs the open-vocabulary object detector on six views, 60$^\circ$ apart, to find objects of the requested category. \textsc{look\_at} turns towards a found object or the estimate and takes one photo, and \textsc{observe} first walks to a point about two metres from it and photographs it from there.
Finally, \textsc{stop} ends the episode and identifies one found object as the target, or none.

\textbf{Active Wi-Fi tools.}
A navigation tool plans its path only to reach a place, so the readings along it may not remove the uncertainty. For example, on a straight walk towards a candidate position the direction of this position hardly changes, so the readings cannot separate it from other positions along the same line.
\textsc{measure} localizes actively. It moves the robot to a place where one more reading tells two candidate positions apart.
However, VLMs struggle to judge from a map which place does so~\cite{topviewrs,frieda}, so \textsc{measure} scores the places on explored free space around the robot and offers the VLM the five places with the highest scores, each with its score and the number of steps to reach it (Fig.~\ref{fig:method}c).
A place $\mathbf{v}$ is scored by how differently the two candidate positions would be measured there.
For each place $\mathbf{v}$, the planned path also provides the array heading $\psi_{\mathbf{v}}$ at arrival.
As in Eq.~(\ref{eq:fusion}), a device at $\mathbf{x}$ would be measured from $\mathbf{v}$ at $s_{\mathbf{v}}(\mathbf{x}) = \sin\bigl(\psi_{\mathbf{v}} - \angle(\mathbf{x}-\mathbf{v})\bigr)$.
The two candidate positions, $A$ and $B$, are the two strongest peaks of $b_t$, each represented by a few nearby positions. The score is
\begin{equation}
D(\mathbf{v}) = \frac{|\mu_A - \mu_B|}{\sqrt{\sigma_A^2 + \sigma_B^2 + \sigma^2}} ,
\label{eq:separation}
\end{equation}
where $\mu_A$ and $\sigma_A^2$ are the mean and the variance of $s_{\mathbf{v}}$ over the positions around $A$, likewise for $B$, and $\sigma$ is the measurement noise.
$D$ is the gap between the readings predicted for the two peaks, relative to their spread and the noise. With a large $D$, one reading at $\mathbf{v}$ clearly favours one of the two peaks, and $D$ is zero where $A$ and $B$ are mirror images for the array.
When $b_t$ has a single peak, or no place reaches $D = 1$, the places are scored instead by the expected information of a reading about the device's position~\cite{hoffmann2010mutual}. To favour nearer places, the ranking subtracts a cost per step.

Since the belief may still be concentrated in a wrong place, we design \textsc{verify}, which tests whether the signal peaks where the robot stands, because signal strength is highest close to the device and does not depend on the measured angles. The absolute signal strength depends on the device, so \textsc{verify} only compares readings. The robot steps 0.5\,m out and back in four directions, and the check passes if no reading around the robot, and no reading recorded earlier at a place farther away, is stronger than the reading at the centre.
When the check fails, \textsc{verify} removes the probability near that spot, and the belief moves to the remaining candidates.

%% file: latex/experiments.tex
\section{Experiments}

Our experiments examine whether \sysname{}, without any training, uses Wi-Fi to reach and identify the target, through two questions:
(\textbf{Q1})~Does \sysname{} outperform the same VLM without Wi-Fi and a Wi-Fi navigation policy trained for the task~\cite{vifinav}?
(\textbf{Q2})~How much does each of the three groundings contribute?

\textbf{Setup.}\label{sec:setup}
Following the episode generation of~\cite{vifinav}, we build 1009 tasks in 42 HSSD homes~\cite{khanna2024hssd} in Habitat from the object-navigation validation split, choosing one instance of the requested category as the target. In 79\% of the tasks the home holds other objects of the same category, so the category alone does not tell which object is the target.
Wi-Fi signal propagation at 5.8\,GHz is simulated using Sionna RT~\cite{hoydis2023sionnart} for a four-antenna linear array. Since HSSD has no material information, which the signal simulation needs, we assign each object ITU material parameters according to its category.
As in~\cite{vifinav}, the robot is a cylinder of radius 0.18\,m that carries the camera 1.3\,m and the antenna array 1.45\,m above the floor, the same height as the device. Each step moves the robot forward 0.25\,m or turns it 30$^\circ$, with a budget of 500 steps for all methods. The object detector is SAM~3~\cite{sam3}.
All \sysname{} rows query one VLM, Qwen3.8-27B (FP8), at temperature 0 and share one prompt except for the part a row changes. We leave other models to future work.

\textbf{Metrics.} \emph{SR}: the success rate of Section~\ref{sec:problem}, where the robot reaches and identifies the target. \emph{Reach}: the robot stops at a viewpoint of the target, whether or not it identifies the target. \emph{Any obj.}: the robot stops at a viewpoint of any object of the category, as in object navigation. \emph{SPL}~\cite{batra2020objectnav}: Reach weighted by the ratio of the shortest path to the walked path. \emph{DTG}: the distance to goal, the geodesic distance in metres from the robot's final position to the nearest viewpoint of the target.

\textbf{Baselines.} We compare with VLFM~\cite{vlfm}, a zero-shot method that searches by category, and the reinforcement-learning policy of~\cite{vifinav}, which navigates from visual and Wi-Fi observations. We follow its implementation and fine-tune it for our task setting. We also replace the VLM by a rule-based policy that walks to the estimate, looks around, checks the signal and identifies the object with the highest support.

\label{sec:results}

\begin{table}[t]
\centering
\caption{Results on the 1009 evaluation tasks (\%; DTG in m). Best in bold; n/a: does not identify a target.}
\label{tab:ladder}
\setlength{\tabcolsep}{3pt}
\renewcommand{\arraystretch}{0.92}
\begin{tabular}{lccccc}
\toprule
Method & SR$\uparrow$ & Reach$\uparrow$ & SPL$\uparrow$ & DTG$\downarrow$ & Any obj.$\uparrow$ \\
\midrule
VLFM~\cite{vlfm} & n/a & 16.3 & 6.6 & 8.37 & 44.5 \\
Trained Wi-Fi policy~\cite{vifinav} & n/a & 50.2 & 21.6 & 4.58 & 54.3 \\
Rule-based policy & 44.0 & 51.9 & 16.9 & 3.91 & 53.8 \\
\midrule
\sysname{} without Wi-Fi & 16.4 & 17.4 & 9.8 & 8.37 & 45.4 \\
\sysname{} (full) & \textbf{55.7} & \textbf{64.2} & \textbf{32.4} & \textbf{3.46} & \textbf{70.4} \\
\quad current spectrum only & 16.0 & 16.7 & 9.8 & 8.39 & 45.4 \\
\quad $-$ definitions & 51.0 & 58.5 & 30.2 & 3.89 & 65.5 \\
\quad $-$ examples & 49.1 & 56.6 & 28.1 & 3.55 & 64.5 \\
\quad $-$ Wi-Fi tools & 49.1 & 55.7 & 29.1 & 3.68 & 62.4 \\
\bottomrule
\end{tabular}
\vspace{-5mm}
\end{table}

\textbf{Q1: Comparison with baselines.}\label{sec:q1}
\sysname{} outperforms every baseline (Table~\ref{tab:ladder}).
It reaches and identifies the target in 55.7\% of the tasks, 39.3 points higher than without Wi-Fi. VLFM and the trained policy stop without identifying a target, so we compare with them on Reach, where \sysname{} obtains 64.2\%, 14.0 points higher than the trained policy and 47.9 higher than VLFM. The rule-based policy is 11.7 points below \sysname{} in SR and 12.3 in Reach.
Without Wi-Fi, the same VLM reaches some object of the category about as often as VLFM (45.4\% and 44.5\%) but the target in only 17.4\%, because the camera finds the category but usually not the target.%

\textbf{Q2: Each grounding.}\label{sec:q2}
The last four rows of Table~\ref{tab:ladder} each replace or remove one part of the full system.
For spatial grounding, giving the VLM the latest angle-of-arrival spectrum as numbers instead of the belief, which also removes the Wi-Fi tools that act on the belief, leaves Reach at only 16.7\%, about the same as without Wi-Fi.
For language grounding, removing the definitions lowers Reach and SR by 5.7 and 4.7 points, and removing the examples by 7.6 and 6.6.
For action grounding, removing the Wi-Fi tools lowers them by 8.5 and 6.6 points.

\textbf{Real-robot trials.}\label{sec:realaoa}
\begin{figure}[t]
\centering
\includegraphics[width=0.92\linewidth]{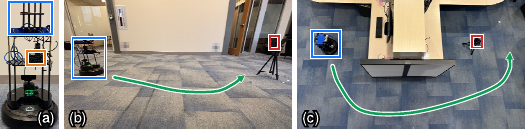}
\caption{(a)~TurtleBot~4 with a commodity Wi-Fi router as CSI receiver (blue; using WiROS~\cite{wiros}) and power bank (orange). (b) Trials in line of sight, and~(c) behind a partition, with the phone (red) and the robot's path (green).}
\vspace{-5mm}
\label{fig:robot}
\end{figure}
We ran the full system on a TurtleBot~4 (Fig.~\ref{fig:robot}a), with the pose from lidar SLAM, Nav2 as the planner, and the same VLM and prompt as in simulation except for the description of the robot. The robot sends its sensor data to edge servers, which run the VLM and the object detector.
The device was a phone on a tripod 3\,m from the start, in line of sight in two trials and behind an office cubicle partition in the other two (Fig.~\ref{fig:robot}b,\,c).
In these four trials, the robot stopped by itself within 1\,m of the phone (0.6--0.9\,m), as at a viewpoint, and identified the object that carried it, after 5--11 decisions.
In line of sight, single readings had a median angle error of 5.3$^\circ$ and the final estimate was on average 0.2\,m from the phone. Behind the partition, these errors were 9.6$^\circ$ and 0.7\,m.

%% file: latex/conclusion.tex
\section{Limitations and Conclusion}
\label{sec:conclusion}
\textbf{Limitations.}
All simulation results use one simulator, one robot and one VLM.
How well \sysname{} carries over to another simulator, to a robot whose camera and antenna array are at a different height, and to smaller or larger VLMs remains to be tested.
We have also not compared with recent agentic navigation systems~\cite{agenticnav,harnessvln} on our tasks.
On the real robot, the four trials took place in one office with the device 3\,m from the start. They show that the system runs with real Wi-Fi signals, and trials in more environments are needed to measure how often it succeeds.

\textbf{Conclusion.}
We have presented \sysname, a zero-shot VLM navigation system that uses Wi-Fi to reach a target beyond line of sight and identify it.
Instead of training a model on Wi-Fi, it grounds Wi-Fi for the VLM in space, in language and in action.
In our experiments, \sysname{} lets the robot reach and identify the target far more often than without Wi-Fi, and each of the three groundings contributes.